\documentclass[11pt, a4paper]{article}
\usepackage[a4paper, margin=2.2cm]{geometry}
\usepackage[utf8]{inputenc}
\usepackage[T1]{fontenc}
\usepackage{lmodern}
\usepackage{microtype}
\usepackage{cite}
\usepackage{amsmath, amssymb}
\usepackage{booktabs}
\usepackage{tabularx}
\usepackage{array}
\usepackage{tikz}
\usetikzlibrary{arrows.meta, positioning, fit, backgrounds, calc}
\usepackage[colorlinks=true, linkcolor=blue, citecolor=blue, urlcolor=blue]{hyperref}
\usepackage{xurl}

\title{\textbf{Neuro-Fuzzy Kolmogorov's Network: Relation to Kolmogorov--Arnold Networks and Open-Source Code}}
\author{Vitaliy Kolodyazhniy\\
\small \texttt{vitaliy.kolodyazhniy@gmail.com} \quad|\quad ORCID: \href{https://orcid.org/0009-0002-1717-4958}{0009-0002-1717-4958}}
\date{December 2026}

\begin{document}

\maketitle

\begin{abstract}
Neuro-Fuzzy Kolmogorov's Network (NFKN), its predecessor Fuzzy Kolmogorov's Network (FKN), and their generalization, the Multilayer Spline-based Fuzzy Neural Network (MS-FNN), were developed between 2004 and 2011 around Kolmogorov's superposition theorem (KST), with learnable piecewise-linear or B-spline functions on the network connections. Kolmogorov--Arnold Networks (KANs; Liu et al., 2024) share this principle. Such superpositions of univariate functions scale linearly with the input dimension and, with fixed knots, can be trained by direct least squares. This technical note shows that, within the range covered by the membership functions, an NFKN or MS-FNN layer with identity activation is a special case of a KAN layer, with zero residual branch ($w_b = 0$) and knots shared by all neurons of the layer. It compares how these networks match the range of the splines to the outputs of the preceding layer: affine rescaling onto $[0, 1]$ (2004/2007), per-epoch knot tracking to the training-set $[\min, \max]$ (2005/2009/2011), and KAN's sample-based grid updates with least-squares refitting of the spline coefficients, which must also accommodate its $\mathrm{silu}(x)$ residual branch. It also documents the linear growth of the number of fuzzy rules with the input dimension, the native handling of categorical and missing inputs, and the deterministic SVD/PCA initialization. The original MATLAB code is archived on Zenodo, and a new open-source PyTorch package, nfkn, reimplements these networks with current training methods.
\end{abstract}

\section{Introduction, Predecessors, and Motivation}

The theoretical basis for representing multivariate continuous functions via compositions of univariate functions originates in Kolmogorov's superposition theorem (KST)~\cite{kolmogorov1957}: any continuous function of $d$ variables can be represented exactly as
\begin{equation}
f(x_1, \dots, x_d) = \sum_{l=1}^{2d+1} g_l\!\left( \sum_{i=1}^{d} \psi_{l,i}(x_i) \right), \qquad (x_1, \dots, x_d) \in [0, 1]^d, \label{eq:kst}
\end{equation}
where $g_l$ and $\psi_{l,i}$ are continuous univariate functions and the inner functions $\psi_{l,i}$ do not depend on $f$. The theorem extends trivially to an arbitrary box $[x_1^{\min}, x_1^{\max}] \times \dots \times [x_d^{\min}, x_d^{\max}]$ by rescaling each input linearly onto $[0, 1]$, with the rescaling absorbed into the inner functions. The inner sums correspond to the hidden layer, and the outer functions $g_l$ to the output layer, of the two-layer networks discussed below. Subsequent refinements and constructive realizations connected KST to neural and fuzzy approximation, including Hecht-Nielsen's~\cite{hechtnielsen1987} mapping network formulation, K\r{u}rkov\'{a}'s~\cite{kurkova1991} approximation bounds, and Sprecher's~\cite{sprecher1996,sprecher1997} numerical implementations. In parallel, spline-based and neuro-fuzzy architectures parameterized univariate edge or synapse mappings directly: Lane et al.~\cite{lane1990} introduced \emph{Spline Net} using B-spline basis functions, while Yamakawa et al.~\cite{yamakawa1992} proposed the \emph{neo-fuzzy neuron} (NFN), in which each input synapse computes a learned piecewise-linear function over triangular membership functions (MFs) forming a partition of unity. Connections between KST, fuzzy rule bases, and additive/spline decompositions were further explored by Yam, Nguyen, \& Kreinovich~\cite{yam1999} and Lopez-Gomez, Yoshida, \& Hirota~\cite{lopezgomez2002}, and Igelnik \& Parikh~\cite{igelnik2003} introduced Kolmogorov's Spline Network.

\noindent\textbf{Practical Motivation.} Grid-based spline and fuzzy models built from tensor products of univariate basis functions grow exponentially with the number of inputs, whereas a superposition of univariate functions and addition, as in~(\ref{eq:kst}), grows only linearly with $d$ while remaining a universal approximator~\cite{kolodyazhniy2009,kolodyazhniy2011}. When the univariate functions are linear in their parameters, as with triangular MFs or B-splines on fixed knots, each layer can be fitted by direct least squares rather than by slow gradient descent~\cite[Sec.~3]{kolodyazhniy2005}, and each learned function can be plotted and inspected as a small one-input rule base. These three properties (linear scaling, fast linear training, and inspectable univariate building blocks) motivated the FKN line of work and reappear in the KAN literature~\cite{liu2024}.

Building on KST and Yamakawa's NFN, Kolodyazhniy and collaborators introduced FKN (2004)~\cite{kolodyazhniy2004,kolodyazhniy2005}, NFKN (2005--2007)~\cite{bodyanskiy2005a,bodyanskiy2005b,kolodyazhniy2005gi,kolodyazhniy2006,kolodyazhniy2007}, and SNFKN/MS-FNN (2009--2011)~\cite{kolodyazhniy2009,kolodyazhniy2011}. A recent survey of KANs~\cite{somvanshi2025} covers the KST and the approximation results of the late 1980s, but not the KST-based neural and neuro-fuzzy networks of the 1990s and 2000s. Recent KAN-era works such as Igali \& Shamoi~\cite{igali2024} and Cheon, Joo, \& Lee~\cite{cheon2026} have begun citing individual papers from this lineage. Neuro-fuzzy KAN variants have also appeared, such as KANFIS~\cite{yong2026}, which likewise uses additive aggregation to avoid the exponential rule growth of ANFIS; the rule counts are compared in Section~4, while an empirical comparison is beyond the scope of this note. Time-series forecasting, an early application of KANs~\cite{vacarubio2024}, was also a main application of FKN/NFKN (see Table~\ref{tab:chronology}). To provide a clear technical record connecting both literatures, this note distinguishes three levels of evidence:
\begin{enumerate}
    \item Formulations \textbf{printed explicitly} in nine publicly indexed 2004--2011 publications.
    \item Algebraic properties \textbf{structurally implied} by the published layer equations.
    \item Algorithmic details \textbf{implemented in original 2004--2012 MATLAB code}, first released publicly on Zenodo in December 2026.
\end{enumerate}
A new PyTorch reimplementation of these networks is described in Section~\ref{sec:package}.

\noindent\textbf{Original Motivation.} FKN was proposed as a KST-based approximator with variable-shape basis functions that generalizes both one-hidden-layer MLPs and RBFNs~\cite[p.~765]{kolodyazhniy2004}. Any one-hidden-layer MLP can be represented by an (N)FKN: the hidden-layer synapses reproduce the linear input weighting exactly on the universe of discourse (UoD, the input range covered by the MFs), since a triangular partition of unity reproduces linear functions, and the output-layer synapses approximate the sigmoids piecewise-linearly to arbitrary accuracy as the number of output-layer MFs grows; Gaussian RBFNs with diagonal widths are covered analogously, with hidden-layer synapses approximating quadratic and output-layer synapses approximating exponential functions. In turn, the universal approximation property of one-hidden-layer MLPs~\cite{cybenko1989,hornik1989} carries over to (N)FKN. Following the multi-resolution approach of Yam et al.~\cite{yam1999}, who showed that a KST representation can be realized exactly by a two-stage fuzzy rule base, FKN admits a fuzzy-rule interpretation as a two-level rule base that avoids the combinatorial explosion of grid-partitioned rule bases, whose number of rules grows as $m^d$ for $m$ MFs per input, such as ANFIS~\cite{jang1993} (see~\cite[p.~194]{bodyanskiy2005b}). This interpretation is limited, however: each rule tests a single input and the rules combine only additively, so no rule expresses a joint condition on several inputs (cf.~\cite[p.~49]{kolodyazhniy2006}), and Yam et al.\ obtain a conventional rule format only through special membership functions that are subnormal and in general not convex~\cite{zadeh1965}. Interpretability therefore holds at the level of individual univariate synapses.

\section{Algebraic Mapping to KAN Layers}

A KAN~\cite{liu2024} of shape $[n_0, n_1, \dots, n_L]$ has $n_l$ nodes in layer $l$; $x_{l,i}$ denotes the value of node $i$ in layer $l$, with $x_{0,i}$ the network inputs and $x_{L,i}$ the outputs. Each edge from node $(l,i)$ to node $(l+1,j)$ carries a trainable univariate activation function $\phi_{l,j,i}$, and each node simply sums its incoming edges, without a further nonlinearity~\cite[Eq.~2.5]{liu2024}:
\begin{equation}
x_{l+1,j} = \sum_{i=1}^{n_l} \phi_{l,j,i}(x_{l,i}), \qquad j = 1, \dots, n_{l+1}, \quad l = 0, \dots, L-1.
\end{equation}
Every activation function has the residual form~\cite[Eqs.~2.10--2.12]{liu2024}
\begin{equation}
\phi(x) = w_b\, b(x) + w_s\, \mathrm{spline}(x), \qquad b(x) = \mathrm{silu}(x) = \frac{x}{1 + e^{-x}}, \qquad \mathrm{spline}(x) = \sum_{i} c_i\, B_i(x),
\end{equation}
where $b(x)$ is a fixed basis function, $w_b$ and $w_s$ are trainable scalar weights, the $c_i$ are trainable coefficients, and the $B_i$ are B-spline basis functions on a grid of $G$ intervals, usually cubic (degree $3$, which~\cite{liu2024} calls the spline order). Each edge has its own $w_b$, $w_s$ and $c_i$; as in~\cite{liu2024}, the edge indices $l, j, i$ are omitted in this equation.

\subsection{FKN and NFKN (Two-Layer Order-2 B-Spline Networks)}

Given $d$ inputs $x_1, \dots, x_d$, $n$ hidden units $h_1, \dots, h_n$, and $Q$ outputs $\hat{y}_1, \dots, \hat{y}_Q$ (with $Q = 1$ in 2004--2005 and general $Q \ge 1$ from 2006 onward), the hidden and output layers are:
\begin{align}
h_r &= \sum_{i=1}^{d} f^{[1,r]}_{i}(x_i) = \sum_{i=1}^{d} \sum_{k=1}^{m_{1,i}} w^{[1,r]}_{i,k}\, \mu^{[1]}_{i,k}(x_i), & r &= 1, \dots, n, \label{eq:nfkn-h} \\
\hat{y}_j &= \sum_{r=1}^{n} f^{[2,j]}_{r}(h_r) = \sum_{r=1}^{n} \sum_{k=1}^{m_{2,r}} w^{[2,j]}_{r,k}\, \mu^{[2]}_{r,k}(h_r), & j &= 1, \dots, Q. \label{eq:nfkn-y}
\end{align}
Here $x_i$ is the $i$-th input, $h_r$ the output of the $r$-th hidden neo-fuzzy neuron, and $\hat{y}_j$ the $j$-th network output. Superscripts give the layer, or the layer and the neuron within it; subscripts give the neuron's input and the MF index. Thus $f^{[1,r]}_{i}$ is the nonlinear synapse of hidden neuron $r$ for input $x_i$, $w^{[1,r]}_{i,k}$ its weight (the consequent of its $k$-th rule), and $\mu^{[1]}_{i,k}$ the $k$-th of the $m_{1,i}$ triangular MFs defined on input $x_i$, which carry no neuron index because they are shared by all hidden neurons. Likewise, $f^{[2,j]}_{r}$, $w^{[2,j]}_{r,k}$ and $\mu^{[2]}_{r,k}$ ($k = 1, \dots, m_{2,r}$) are the synapses, weights and MFs of the output layer, whose inputs are the hidden outputs $h_r$. The MFs on each input form a partition of unity ($\sum_k \mu(u) = 1$) over their covered domain.

Equations~(\ref{eq:nfkn-h})--(\ref{eq:nfkn-y}) correspond to the two-level fuzzy rule base introduced with FKN in 2004~\cite[Eqs.~5--6]{kolodyazhniy2004} and stated for $Q$ outputs and variable MF counts in~\cite[Eqs.~5--6]{kolodyazhniy2006}:
\begin{align}
&\text{IF } x_i \text{ IS } X_{i,k} \text{ THEN } h_1 = d\, w^{[1,1]}_{i,k} \text{ AND} \dots \text{AND } h_n = d\, w^{[1,n]}_{i,k}, \\
&\text{IF } h_r \text{ IS } O_{r,k} \text{ THEN } \hat{y}_1 = n\, w^{[2,1]}_{r,k} \text{ AND} \dots \text{AND } \hat{y}_Q = n\, w^{[2,Q]}_{r,k},
\end{align}
for $i = 1, \dots, d$, $k = 1, \dots, m_{1,i}$ in the first level and $r = 1, \dots, n$, $k = 1, \dots, m_{2,r}$ in the second, where $X_{i,k}$ and $O_{r,k}$ are the antecedent fuzzy sets (with labels such as SMALL, MEDIUM or LARGE) defined by the MFs $\mu^{[1]}_{i,k}$ and $\mu^{[2]}_{r,k}$. Each rule serves all neurons of the next layer at once, with one consequent per neuron. The factors $d$ and $n$ appear because the inference averages the consequents over all rules of a level, weighted by their firing strengths, which sum to $d$ in the first level and to $n$ in the second because of the partition of unity; the result is exactly~(\ref{eq:nfkn-h})--(\ref{eq:nfkn-y}). The rule base has $\sum_{i=1}^{d} m_{1,i} + \sum_{r=1}^{n} m_{2,r}$ rules, linear in $d$ (Section~4).

Variable per-input MF counts ($m_{1,i}, m_{2,r}$) and an explicit diagram of shared hidden-layer MFs were introduced by Kolodyazhniy \& Otto~\cite[Eq.~3, p.~274; Fig.~4, p.~276]{kolodyazhniy2005gi}. Between the outermost centers, triangular MFs are identical to B-splines of order $q = 2$ (degree $1$). Beyond them, the outermost MFs of FKN/NFKN stay at $1$ (constant extrapolation), whereas B-splines drop to $0$; since the UoD of each layer is matched to the training-set range of its inputs (Section~3), this difference arises only for unseen data outside that range. Within the UoD, FKN/NFKN is therefore a special case of a KAN of shape $[d, n, Q]$, in which NFKN layer $[l]$ corresponds to KAN layer index $l-1$, i.e., $f^{[1,r]}_{i} = \phi_{0,r,i}$ and $f^{[2,j]}_{r} = \phi_{1,j,r}$, with:
\begin{itemize}
    \item Zero residual branch: $w_b = 0$ on every edge.
    \item Absorbed spline scaling: the NFKN weights equal $w_s c_k$ of the corresponding edge, e.g., $w^{[1,r]}_{i,k} = w_s c_k$ for $\phi_{0,r,i}$, with basis functions $B_k = \mu^{[1]}_{i,k}$.
    \item Shared per-input knot partitions: all neurons in a layer share the univariate basis for each input coordinate.
\end{itemize}
The converse does not hold: a KAN with nonzero residual branches or with different knots on the edges leaving the same node is in general not an FKN/NFKN.

\subsection{SNFKN and MS-FNN (Arbitrary Depth, B-Spline Orders \texorpdfstring{$q \in \{1, 2, 3, 4\}$}{q = 1 to 4})}

ESANN 2009~\cite{kolodyazhniy2009} (SNFKN, $q = 4$) and FCTA 2011~\cite{kolodyazhniy2011} (MS-FNN, arbitrary depth $L \ge 2$, $n_0 = d$ inputs, $n_L = Q$ outputs) parameterize each synapse using normalized B-splines of order $q \in \{1, 2, 3, 4\}$ (order $q$ = degree $q-1$; $q = 1$ gives piecewise-constant, $q = 2$ triangular MFs). This order is one higher than the degree, which~\cite{liu2024} calls the spline order, so KAN's default cubic splines have $q = 4$. Each MS-FNN layer computes
\begin{equation}
z^{[l,j]} = \sum_{i=1}^{n_{l-1}} f^{[l,j]}_{i}\!\left(o^{[l-1,i]}\right) = \sum_{i=1}^{n_{l-1}} \sum_{k=1}^{m_{l,i}} w^{[l,j]}_{i,k}\, B^{[l]}_{i,k}\!\left(o^{[l-1,i]}\right), \qquad o^{[l,j]} = \sigma^{[l]}\!\left(z^{[l,j]}\right). \label{eq:msfnn}
\end{equation}
As in Section~2.1, superscripts give the layer, or the layer and the neuron within it, and subscripts give the neuron's input and the basis-function index. Here $o^{[0,i]} = x_i$ ($i = 1, \dots, n_0$, with $n_0 = d$) are the network inputs, $o^{[l,j]}$ is the output of neuron $j$ in layer $l$ ($l = 1, \dots, L$; $n_l$ neurons, with $n_L = Q$ outputs), $z^{[l,j]}$ is the sum of its synapse outputs, $f^{[l,j]}_{i}$ is its nonlinear synapse for input $i$, $B^{[l]}_{i,k}$ is the $k$-th of the $m_{l,i}$ normalized B-spline basis functions defined on input $i$ of layer $l$, which carry no neuron index because they are shared by all neurons of that layer, $w^{[l,j]}_{i,k}$ is the corresponding weight of neuron $j$, and $\sigma^{[l]}$ is the node post-activation of layer $l$.

Unlike the 2004 rules of Section~2.1, whose consequents are the neuron outputs themselves, the rules of FCTA 2011 are stated for individual synapses: every input $i$ of layer $l$ contributes $m_{l,i}$ rules of the form ``IF $o^{[l-1,i]}$ IS $O^{[l]}_{i,k}$ THEN $f^{[l,1]}_{i} = w^{[l,1]}_{i,k}$, \dots, $f^{[l,n_l]}_{i} = w^{[l,n_l]}_{i,k}$''~\cite[Eq.~4]{kolodyazhniy2011}, where the fuzzy set $O^{[l]}_{i,k}$ is defined by $B^{[l]}_{i,k}$. Since the consequents are the synapse outputs $f^{[l,j]}_i$, which are then summed in~(\ref{eq:msfnn}), no scaling factor $n_{l-1}$ appears.

For $q > 2$, the B-spline membership functions are not normal~\cite[p.~476]{kolodyazhniy2011}, and marginal boundary functions are added at the domain endpoints following Zhang \& Knoll~\cite{zhang1998} to maintain partition of unity across the support interval (outer sentinel knots~\cite[p.~155]{kolodyazhniy2009}; marginal B-function centers spanning $[-0.5, 1.5]$ for nominal $[0, 1]$~\cite[Fig.~1, p.~476]{kolodyazhniy2011}). MS-FNN supports \textbf{Identity, Sigmoid, and Softmax} (output layer) node post-activations $\sigma^{[l]}$. When $\sigma^{[l]}(z) = z$ in all layers, an $L$-layer MS-FNN is, within the UoD, likewise a special case of a KAN of shape $[n_0, \dots, n_L]$ with $\phi_{l-1,j,i} = f^{[l,j]}_{i}$, $w_b = 0$, and shared per-input knot partitions.

\begin{table}[htbp]
\centering
\caption{Architectural comparison between FKN/NFKN, MS-FNN, and KAN.}
\label{tab:arch_compare}
\small
\begin{tabularx}{\textwidth}{>{\bfseries}lXXX}
\toprule
Architectural Feature & FKN / NFKN (2004--2007) & MS-FNN (2009--2011) & KAN~\cite{liu2024} \\
\midrule
Network depth $L$ & $L = 2$ (inner and outer KST layers) & Arbitrary $L \ge 2$ & Arbitrary $L \ge 2$ \\
Univariate basis & Triangular MFs (order $q = 2$, degree $1$) & B-splines ($q \in \{1, 2, 3, 4\}$) with boundary completion & B-splines (usually cubic: degree $3$, $q = 4$) \\
Residual term $w_b\, b(x)$ & None ($w_b = 0$) & None ($w_b = 0$) & $w_b\,\mathrm{silu}(x)$ \\
Node post-activation $\sigma^{[l]}$ & Identity & Identity, Sigmoid, or Softmax (output) & Identity \\
Knot partition sharing & Shared per input coordinate $i$ in layer $l$ & Shared per input coordinate $i$ in layer $l$ & Per-edge in general; shared per input in grid updates \\
\bottomrule
\end{tabularx}
\end{table}

\begin{figure}[htbp]
\centering
\begin{tikzpicture}[
    >=Latex,
    font=\small,
    input/.style={circle, draw=black, fill=gray!10, minimum size=7mm, inner sep=1pt},
    sum/.style={circle, draw=black, fill=white, minimum size=6.5mm, inner sep=0pt, font=\normalsize},
    syn/.style={rectangle, draw=blue!70!black, fill=blue!6, rounded corners=2pt, minimum width=17mm, minimum height=6.5mm, font=\scriptsize, inner sep=2pt},
    group/.style={rectangle, draw=black!50, dashed, rounded corners=3pt, inner sep=4pt},
    arr/.style={->, thick, black!75}
]

\node[input] (x1) at (0, 2.2) {$x_1$};
\node[font=\small] at (0, 0.75) {$\vdots$};
\node[input] (xd) at (0, -0.7) {$x_d$};

\node[syn] (f111) at (2.8, 2.75) {$f^{[1,1]}_{1}(x_1)$};
\node[font=\scriptsize] at (2.8, 2.15) {$\vdots$};
\node[syn] (f1n1) at (2.8, 1.55) {$f^{[1,n]}_{1}(x_1)$};

\node[syn] (f11d) at (2.8, -0.15) {$f^{[1,1]}_{d}(x_d)$};
\node[font=\scriptsize] at (2.8, -0.75) {$\vdots$};
\node[syn] (f1nd) at (2.8, -1.35) {$f^{[1,n]}_{d}(x_d)$};

\begin{scope}[on background layer]
    \node[group, fill=blue!2, fit=(f111)(f1n1), label={[font=\scriptsize, text=blue!70!black]above:Shared MFs ($m_{1,1}$)}] (g11) {};
    \node[group, fill=blue!2, fit=(f11d)(f1nd), label={[font=\scriptsize, text=blue!70!black]below:Shared MFs ($m_{1,d}$)}] (g1d) {};
\end{scope}

\node[sum] (h1) at (5.6, 1.9) {$+$};
\node[font=\small] at (5.6, 0.75) {$\vdots$};
\node[sum] (hn) at (5.6, -0.4) {$+$};

\node[syn, draw=teal!70!black, fill=teal!6] (f211) at (8.4, 2.75) {$f^{[2,1]}_{1}(h_1)$};
\node[font=\scriptsize] at (8.4, 2.15) {$\vdots$};
\node[syn, draw=teal!70!black, fill=teal!6] (f2Q1) at (8.4, 1.55) {$f^{[2,Q]}_{1}(h_1)$};

\node[syn, draw=teal!70!black, fill=teal!6] (f21n) at (8.4, -0.15) {$f^{[2,1]}_{n}(h_n)$};
\node[font=\scriptsize] at (8.4, -0.75) {$\vdots$};
\node[syn, draw=teal!70!black, fill=teal!6] (f2Qn) at (8.4, -1.35) {$f^{[2,Q]}_{n}(h_n)$};

\begin{scope}[on background layer]
    \node[group, fill=teal!2, fit=(f211)(f2Q1), label={[font=\scriptsize, text=teal!70!black]above:Shared MFs ($m_{2,1}$)}] (g21) {};
    \node[group, fill=teal!2, fit=(f21n)(f2Qn), label={[font=\scriptsize, text=teal!70!black]below:Shared MFs ($m_{2,n}$)}] (g2n) {};
\end{scope}

\node[sum] (y1) at (11.2, 1.9) {$+$};
\node[font=\small] at (11.2, 0.75) {$\vdots$};
\node[sum] (yQ) at (11.2, -0.4) {$+$};

\node[right=4mm of y1, font=\small] (out1) {$\hat{y}_1$};
\node[right=4mm of yQ, font=\small] (outQ) {$\hat{y}_Q$};

\draw[arr] (x1.east) -- ++(0.35,0) |- (f111.west);
\draw[arr] (x1.east) -- ++(0.35,0) |- (f1n1.west);
\draw[arr] (xd.east) -- ++(0.35,0) |- (f11d.west);
\draw[arr] (xd.east) -- ++(0.35,0) |- (f1nd.west);

\draw[arr] (f111.east) -- (h1.west);
\draw[arr] (f11d.east) -- (h1.west);
\draw[arr] (f1n1.east) -- (hn.west);
\draw[arr] (f1nd.east) -- (hn.west);

\draw[arr] (h1.east) -- node[above, font=\scriptsize, pos=0.45] {$h_1$} ++(0.8,0) |- (f211.west);
\draw[arr] (h1.east) -- ++(0.8,0) |- (f2Q1.west);
\draw[arr] (hn.east) -- node[below, font=\scriptsize, pos=0.45] {$h_n$} ++(0.8,0) |- (f21n.west);
\draw[arr] (hn.east) -- ++(0.8,0) |- (f2Qn.west);

\draw[arr] (f211.east) -- (y1.west);
\draw[arr] (f21n.east) -- (y1.west);
\draw[arr] (f2Q1.east) -- (yQ.west);
\draw[arr] (f2Qn.east) -- (yQ.west);

\draw[arr] (y1.east) -- (out1.west);
\draw[arr] (yQ.east) -- (outQ.west);

\node[rectangle, draw=black!40, fill=gray!4, rounded corners=3pt, text width=12.6cm, inner sep=6pt, font=\scriptsize, align=center] (inset) at (5.7, -2.95) {%
    \textbf{Edge-level correspondence:}\quad
    \textbf{NFKN / MS-FNN synapse:} $f(x) = \sum_{k=1}^{m} w_k\, B_k(x)$ \;($w_b = 0$)
    \quad $\longleftrightarrow$ \quad
    \textbf{KAN edge:} $\phi(x) = w_b\,\mathrm{silu}(x) + w_s \sum_{k} c_k\, B_k(x)$
};

\end{tikzpicture}
\caption{Multi-output NFKN architecture ($d \to n \to Q$, matching the auto-associative formulation $Q = d$ in \emph{IJUFKS} 2007~\cite{kolodyazhniy2007} and multi-class models from \emph{Fuzzy Days} 2006~\cite{kolodyazhniy2006} onward) with shared per-input membership-function partitions and variable counts $m_{1,i}$ and $m_{2,r}$. The bottom inset shows how each edge corresponds to a KAN edge with zero residual branch ($w_b = 0$) and absorbed spline scaling ($w_k = w_s c_k$).}
\label{fig:nfkn_kan}
\end{figure}
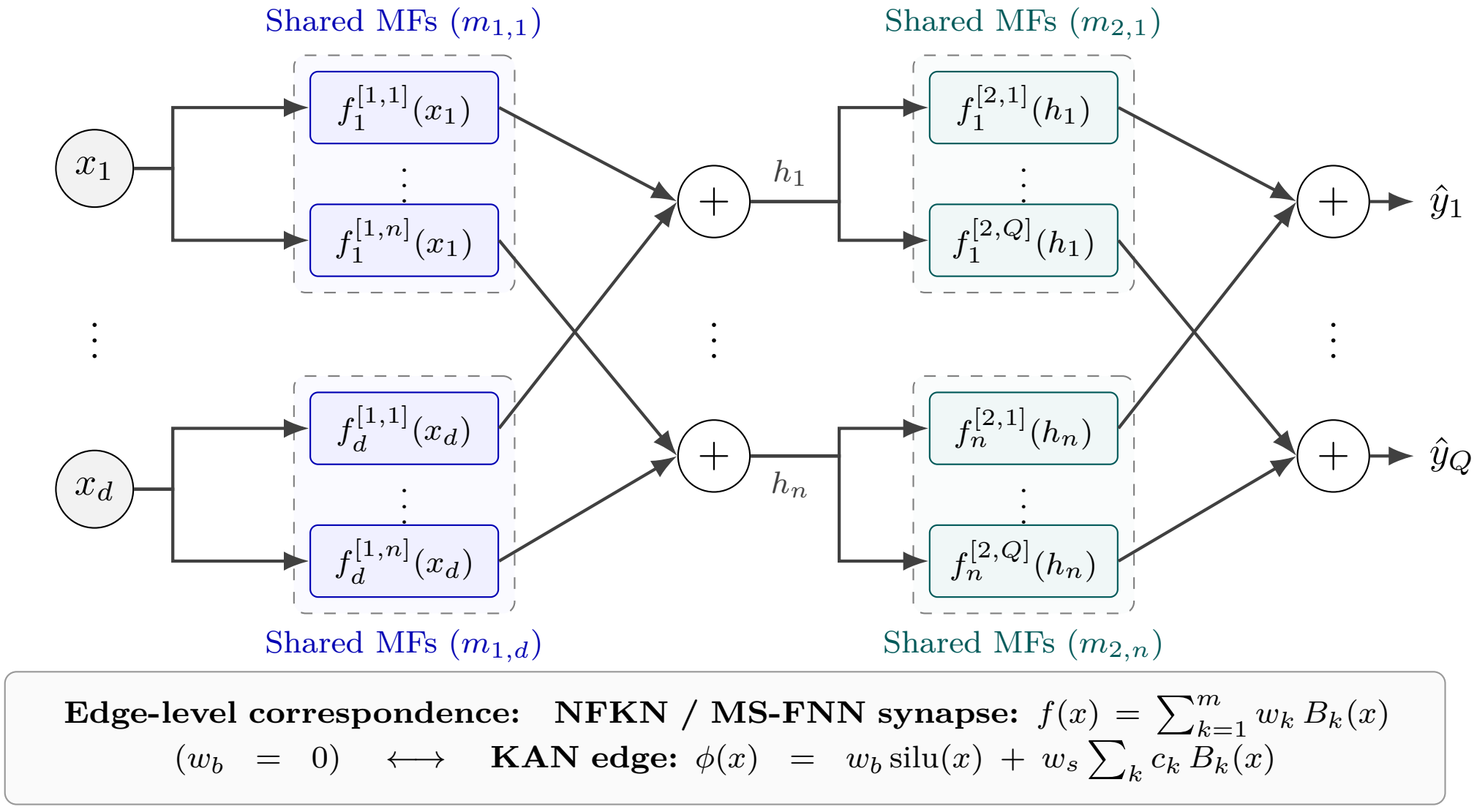

\section{Universe-of-Discourse Domain Alignment}

Because spline basis functions have compact support, hidden-layer outputs can drift outside the support of downstream basis functions during training. In every model version and software implementation (including the Zenodo archives), \textbf{for all layers following the input layer whose preceding layer uses identity activation} (FKN, NFKN, and identity-activated MS-FNN), the downstream MF/spline UoD was matched to the training-set range of the preceding layer's outputs via one of two exact mechanisms, even where page limits prevented elaborating on this in print. The sole exception is \textbf{MS-FNN layers preceded by sigmoid activation}, where the $[0, 1]$ input domain is guaranteed automatically by the sigmoid function itself.

\begin{enumerate}
    \item \textbf{Affine hidden-output rescaling onto $[0, 1]$ under fixed partitions (2004, 2007):} Implemented in \texttt{trainfkn.m} (2004) and printed explicitly in \emph{IJUFKS} 2007~\cite[Sec.~3, p.~574; Eq.~17, p.~578]{kolodyazhniy2007}, where it is applied after each hidden-layer weight update, i.e., every epoch. Using the empirical batch range $[\underline{h}_r, \overline{h}_r]$ of hidden output $h_r$, setting
    \begin{equation}
    \tilde{h}_r = \frac{h_r - \underline{h}_r}{\overline{h}_r - \underline{h}_r} \in [0, 1]
    \end{equation}
    is represented \textbf{exactly} by the hidden-layer spline weights because $\sum_k \mu^{[1]}_{i,k}(x_i) = 1$ and there is no residual term ($w_b = 0$):
    \begin{equation}
    \tilde{w}^{[1,r]}_{i,k} = \frac{w^{[1,r]}_{i,k} - \underline{h}_r / d}{\overline{h}_r - \underline{h}_r}.
    \end{equation}
    All downstream knots stay stationary on $[0, 1]$. The rescaling itself changes the input--output mapping (the output synapses now receive $\tilde{h}_r$ instead of $h_r$); in FKN this is absorbed by the subsequent least-squares refit of the output layer within the alternating training scheme.

    \item \textbf{Per-epoch $[\min, \max]$ knot drift with optional post-training re-set to $[0, 1]$ (2005, 2006, 2009, 2011):} Implemented in \texttt{trainnfkn.m} (2005), visible in the non-unit hidden-output domain $[7, 15] \times [3, 9]$ in \emph{Fuzzy Days} 2006~\cite[Fig.~2, p.~48]{kolodyazhniy2006}, used for SNFKN in ESANN 2009, whose MFs are equidistantly spaced over the range of each NFN input~\cite[p.~155]{kolodyazhniy2009}, i.e., for the output layer over the range of the hidden outputs, and printed explicitly for identity-preceded MS-FNN layers in \emph{FCTA} 2011~\cite[Sec.~4, p.~478]{kolodyazhniy2011}, citing the intermediate-variable normalization principle of Wang, Zeng, \& Keane~\cite{wang2009}. Downstream knots are re-spaced each epoch over $[\min(o^{[l-1,i]}), \max(o^{[l-1,i]})]$, which gradually ``inflates'' the knot spacing following an approximately linear trend~\cite[p.~478]{kolodyazhniy2011}. FCTA 2011 notes that after training the knots \emph{can} be re-set to their initial positions on $[0, 1]$, with the preceding layer's weights rescaled accordingly, without affecting the overall input--output mapping; this re-set is not part of the archived MS-FNN code, whose RPROP training uses knot re-positioning only.

    \item \textbf{Contrast with KAN grid updates (2024)~\cite{liu2024,pykan}:} Because each KAN edge function contains the residual term $w_b\,\mathrm{silu}(x)$, which is not invariant under an affine rescaling of its input, such a rescaling of the activations cannot be absorbed exactly into the spline coefficients. KAN instead updates its spline grids from the current activations, placing the knots uniformly over their range or by sample quantiles (or a blend of both), which also serves grid extension; each edge function is re-evaluated on sample points and its spline coefficients are refitted by \textbf{least squares}.
\end{enumerate}

All versions also preserve the partition of unity for inputs outside the matched range. In FKN/NFKN, the outermost triangular MFs stay at $1$ beyond the outermost centers (Section~2.1); ESANN 2009~\cite{kolodyazhniy2009} carries the same safeguard over to B-splines by setting the outermost knots to very large negative and positive values~\cite[p.~155]{kolodyazhniy2009} (implemented as $\pm$\texttt{realmax} knots in \texttt{nfssynapse.m}).

\section{Linear Rule-Count Scaling}

To avoid the exponential rule explosion ($m^d$ rules for $m$ MFs per input) of grid-partitioned fuzzy systems such as ANFIS~\cite{jang1993} (cf.\ the comparison of parameter complexity for product and additive fuzzy systems in~\cite[App.~B, Thm.~B.4]{yong2026}), FKN and NFKN scale linearly in input dimension and hidden width:
\begin{itemize}
    \item \textbf{Uniform MF counts} ($m_{1,i} = m_1$ for all inputs, $m_{2,r} = m_2$ for all hidden neurons): $N_R^{\mathrm{FKN}} = d \cdot m_1 + n \cdot m_2$ \cite[Eq.~7, p.~633]{kolodyazhniy2005}, \cite[Eq.~7, p.~194]{bodyanskiy2005b}; the underlying two-level rule base also appears in~\cite[Eqs.~5--6]{kolodyazhniy2004} and~\cite[Eqs.~5--6]{bodyanskiy2005a}.
    \item \textbf{Heterogeneous per-feature counts:} $N_R^{\mathrm{NFKN}} = \sum_{i=1}^d m_{1,i} + \sum_{r=1}^n m_{2,r}$ \cite[Eq.~7, p.~43]{kolodyazhniy2006}, \cite[Eq.~7, p.~575]{kolodyazhniy2007}, building on the variable MF counts $m_{1,i}, m_{2,r}$ introduced in~\cite[Eq.~3, p.~274]{kolodyazhniy2005gi}.
\end{itemize}
In KAN terms, each rule corresponds to one shared univariate basis function, so the rule count grows linearly with $d$ in the same way as the number of spline coefficients of a KAN.

KANFIS~\cite{yong2026} avoids the $m^d$ growth through the same kind of additive structure, but counts rules differently: a rule corresponds to a hidden unit that sums its edge functions over all inputs~\cite[Eqs.~6--7, App.~A.1]{yong2026}, so the number of antecedent terms per rule, rather than the number of rules, grows linearly with $d$. In FKN/NFKN, each rule has a single antecedent, and the MFs are shared by all neurons of a layer. Moreover, FKN/NFKN represents the outer functions of KST by second-level synapses, whereas a single-layer KANFIS combines its hidden units linearly~\cite[Eq.~10]{yong2026}.

\section{Categorical and Missing Inputs}

Since each input has its own MFs and synapses, categorical and missing values can be handled per input, without changing the rest of the network:
\begin{itemize}
    \item \textbf{Native categorical encoding:} Each category value of a categorical input corresponds to one MF and is encoded by the center of that MF, avoiding binary/one-hot input expansion (first printed in~\cite[p.~277]{kolodyazhniy2005gi}, tested on \emph{Australian credit} and \emph{German credit}; restated in~\cite[Sec.~2, p.~43]{kolodyazhniy2006}). Evaluated at the category codes, the triangular MFs take the value $1$ for the matching category and $0$ for all others, so they act as singleton (indicator) MFs; equivalently, order-1 (degree-0) B-splines centered on the codes. Each category value thus selects exactly one synaptic weight.
    \item \textbf{Native missing-value handling:} When feature $x_i$ is missing (\texttt{NaN}), all MFs on synapse $i$ evaluate to zero, giving zero synaptic contribution without dropping rows~\cite[Sec.~2, p.~43]{kolodyazhniy2006}.
\end{itemize}

\section{Initialization and Optimization}

\begin{itemize}
    \item \textbf{Deterministic initialization:} Closed-form exponential weight spacing (2004--2005)~\cite{kolodyazhniy2004,kolodyazhniy2005,bodyanskiy2005a,bodyanskiy2005b}, PCA loadings on input/hidden membership matrices (2007, 2009)~\cite{kolodyazhniy2007,kolodyazhniy2009}, and layer-wise SVD on column-centered basis activation matrices $\bar{\mathbf{M}}^{[l]} = U \Sigma V^T$ (2011)~\cite[Eq.~10, p.~477]{kolodyazhniy2011}, with linear $0 \to 1$ initialization when $n_l = 1$~\cite[p.~478]{kolodyazhniy2011}.
    \item \textbf{Optimization:} Because the synapses are linear in their parameters, the output layer (and, in FKN, both layers alternately) can be fitted by any direct least-squares (LS) solver: regularized (ridge) batch LS in print~\cite[Eq.~17]{kolodyazhniy2004} ($\eta = 10^{-5}$), recursive LS for the NFKN output layer~\cite[p.~196]{bodyanskiy2005b}, and a choice of regularized inverse, recursive least squares estimation (RLSE, \texttt{rlse.m}) or pseudoinverse in the toolbox code. On this basis, FKN~\cite{kolodyazhniy2004} uses alternating LS for both layers, while NFKN and SNFKN~\cite{bodyanskiy2005b,kolodyazhniy2009} use hybrid LS for the output weights plus normalized gradient descent~\cite{jang1992} for the hidden layer. MS-FNN as published in~\cite{kolodyazhniy2011} trains all layers with RPROP~\cite{riedmiller1993,igel2003}, without LS; the archived code~\cite{kolodyazhniy2026b} additionally supports LS for the output layer combined with RPROP for the hidden layers (\texttt{trainls.m}). For classification, the NFKN of~\cite{kolodyazhniy2006} uses a batch multi-output perceptron update rule~\cite{shynk1990}, whereas MS-FNN~\cite[Secs.~2 and 4]{kolodyazhniy2011} minimizes the cross-entropy, with a sigmoid output for two classes and softmax outputs for more than two. Kolodyazhniy \& Otto~\cite[Sec.~5, pp.~279--280]{kolodyazhniy2005gi} also noted future tuning of MF centers via gradients or 1D per-synapse clustering and sequential training with recursive least squares for large datasets.
\end{itemize}

\section{Verified Chronology and Code}

\subsection{Chronology of Nine Publicly Indexed Publications (2004--2011)}

All printed entries in Table~\ref{tab:chronology} refer to publicly indexed proceedings and journals. The last column gives, for each publication, the domain-alignment mechanism of Section~3 as printed or as implemented in code.

\begin{table}[htbp]
\centering
\caption{Verified chronology of nine publicly indexed FKN, NFKN, SNFKN, and MS-FNN publications (2004--2011).}
\label{tab:chronology}
\scriptsize
\setlength{\tabcolsep}{4pt}
\begin{tabularx}{\textwidth}{>{\bfseries\raggedright\arraybackslash}p{0.75cm} >{\raggedright\arraybackslash}p{1.6cm} >{\raggedright\arraybackslash}p{3.3cm} >{\raggedright\arraybackslash}p{2.35cm} >{\raggedright\arraybackslash}p{2.95cm} >{\raggedright\arraybackslash}X}
\toprule
Year & Publication & Rule Count / Architecture in Print & Deterministic Init & Benchmarks and Applications & UoD / Knot Handling (Print vs.\ Code) \\
\midrule
2004 & \emph{KES 2004}~\cite{kolodyazhniy2004} & Two-level rule base, Eqs.\ (5)--(6), p.\ 765 & Exponential formula, Eq.\ (18), p.\ 767 & Two spirals; Mackey--Glass ($\tau = 30$) & Implied by two-MF linearization, Eqs.\ (11)--(12), p.\ 766; $[0, 1]$ hidden-weight rescaling in \texttt{trainfkn.m} \\
\addlinespace
2004/ 2005 & \emph{8th Fuzzy Days}~\cite{kolodyazhniy2005} & Explicit: $N_R^{\mathrm{FKN}} = d m_1 + n m_2$, Eq.\ (7), p.\ 633 & Exponential formula, Eq.\ (19), p.\ 635 & XOR; Mackey--Glass ($\tau = 17$); hourly electric load & Implied by Eqs.\ (12)--(13), p.\ 634; domain matched in code (Section~3) \\
\addlinespace
2005 & \emph{LIT 2005}~\cite{kolodyazhniy2005gi} & Variable $m_{1,i}, m_{2,r}$, Eq.\ (3), p.\ 274; shared MFs diagram, Fig.\ 4, p.\ 276; hybrid LS + normalized GD, Eqs.\ (5)--(6), p.\ 277 & Not printed & 24-h-ahead electric load; UCI: Wisconsin breast cancer, Australian and German credit & Fixed equidistant triangular MFs over input range \& single-MF categorical encoding (p.\ 277); domain matched in code \\
\addlinespace
2005 & \emph{ICANN 2005}~\cite{bodyanskiy2005a} & Two-level rule base, Eqs.\ (5)--(6), p.\ 3; linear-in-$d$ complexity (Sec.\ 1, p.\ 2) & Exponential formula, Eq.\ (16), p.\ 4 & Two spirals; Mackey--Glass ($\tau = 17$) & Fixed equidistant triangular MFs (Sec.\ 2, p.\ 2); implied by Eq.\ (15), p.\ 4; domain matched in code \\
\addlinespace
2005 & \emph{KI 2005}~\cite{bodyanskiy2005b} & Explicit: $N_R^{\mathrm{FKN}} = d m_1 + n m_2$, Eq.\ (7), p.\ 194; grid equivalence, Eq.\ (8), pp.\ 194--195 & Exponential formula, Eq.\ (16), p.\ 197 & Mackey--Glass ($\tau = 17$), direct and iterated; Wisconsin breast cancer & Fixed MFs (Sec.\ 4.3, p.\ 199); implied by Eq.\ (15), p.\ 196; per-epoch output grid re-spacing in \texttt{trainnfkn.m} \\
\addlinespace
2006 & \emph{9th Fuzzy Days}~\cite{kolodyazhniy2006} & Multi-output ($Q$ classes): $N_R^{\mathrm{NFKN}} = \sum_i m_{1,i} + \sum_r m_{2,r}$, Eq.\ (7), p.\ 43 & Not printed & UCI: Iris, Wisconsin breast cancer, Australian and German credit & Fixed equidistant triangular MFs, categorical MF-center encoding (singleton-equivalent), zero-firing missing inputs (Sec.\ 2, p.\ 43); hidden outputs on $[7, 15] \times [3, 9]$ (Fig.\ 2, p.\ 48) \\
\addlinespace
2007 & \emph{IJUFKS}~\cite{kolodyazhniy2007} & Auto-associative ($Q = d$): $N_R^{\mathrm{NFKN}} = \sum_i m_{1,i} + \sum_r m_{2,r}$, Eq.\ (7), p.\ 575 & PCA loadings on input MFs; zero output weights (Sec.\ 4.3, p.\ 578) & Helix (nonlinear PCA); wastewater treatment plant data & \textbf{Explicit} hidden-weight rescaling onto $[0, 1]$ under fixed partitions (Sec.\ 3, p.\ 574; Eq.\ 17, p.\ 578) \\
\addlinespace
2009 & \emph{ESANN 2009}~\cite{kolodyazhniy2009} & Two-level rule base, Eq.\ (3), p.\ 154 (``SNFKN'' for $q = 4$, Sec.\ 4, p.\ 156) & PCA loadings on input MFs (Sec.\ 3, p.\ 156) & Iterated prediction: Mackey--Glass ($\tau = 17$), Santa Fe laser & Equidistant B-splines ($q = 2, 4$) over the range of each NFN input + marginal boundary functions + outer sentinel knots (Fig.\ 1, Sec.\ 2, p.\ 155); per-epoch $[\min, \max]$ knot re-spacing in code \\
\addlinespace
2011 & \emph{FCTA 2011}~\cite{kolodyazhniy2011} & Fuzzy rules per synapse, Eq.\ (4), p.\ 476; arbitrary depth $L \ge 2$, Eq.\ (3), p.\ 476 & Layer-wise SVD on centered $\bar{\mathbf{M}}^{[l]}$, Eq.\ (10), p.\ 477 & Mackey--Glass ($\tau = 17$); $N$-parity ($N \le 20$); two spirals; UCI letter recognition & \textbf{Explicit} per-epoch $[\min, \max]$ knot drift on identity-preceded layers + optional post-training re-set to $[0, 1]$ (Sec.\ 4, p.\ 478; re-set not in archived code); sigmoid-preceded layers bounded on $[0, 1]$ automatically \\
\bottomrule
\end{tabularx}
\end{table}

\subsection{Archived MATLAB Code}

To support reproducibility and historical verification, the original MATLAB backup archives (previously unpublished) were released publicly on Zenodo in December 2026, preserving original internal filesystem timestamps and using concept DOIs:
{\raggedright
\begin{itemize}
    \item \textbf{NFKN MATLAB Toolbox (original M-files dated \texttt{2004-02-06} to \texttt{2005-12-11}):} \texttt{nfkn\_toolbox\_m-only.zip} (28.4 kB, 27 \texttt{.m} files, earliest \texttt{rlse.m}, archive packed \texttt{2007-11-23})~\cite{kolodyazhniy2026a}. Contains \texttt{trainfkn.m} (exact $[0, 1]$ hidden-output weight rescaling), \texttt{trainnfkn.m} (per-epoch output-layer grid re-spacing between batch hidden minimum and maximum), and \texttt{m/p/} variants (\texttt{trainpfkn.m}, \texttt{trainpnfkn.m}, \texttt{traintpfkn.m}, \texttt{traintpnfkn.m}); no benchmark scripts are included.
    \item \textbf{MS-FNN MATLAB Archive (internal files dated \texttt{2005-06-20} to \texttt{2012-01-24}, covering 2005 toolbox helpers to 2012 experiment scripts):} \texttt{msfnn\_matlab.zip} (1.0 MB, 45 entries)~\cite{kolodyazhniy2026b}, linked as a supplement to \emph{FCTA} 2011~\cite{kolodyazhniy2011} and requiring the NFKN toolbox~\cite{kolodyazhniy2026a}. Contains multi-layer B-spline routines (\texttt{nfssynapse.m}, \texttt{nfslayer.m}, \texttt{nfsnet.m}), activations (\texttt{sigm.m}, \texttt{dsigm.m}, \texttt{isigm.m}, \texttt{softmax2.m}), initialization (\texttt{init\_pca.m}, \texttt{init\_fcm.m}), training (\texttt{trainnfsn.m}, \texttt{trainls.m}, and \texttt{trainlsce.m} with cross-entropy), benchmark scripts (Mackey--Glass with $\tau = 17$ and $\tau = 30$, laser, two spirals, $N$-parity, and UCI letter recognition), \texttt{README.txt}, and \texttt{MANIFEST.csv}.
    \item \textbf{Unpublished Prototype: FKN/NFKN with First-Order Takagi--Sugeno Synapses (original 2008 M-files dated \texttt{2008-10-13} to \texttt{2008-10-20}, with 2005/2009 helpers and 2026 Octave-compatible wrappers/demos):} \texttt{nfkn\_ts\_matlab\_2008.zip} (19.6~kB, 20 files; derived from the NFKN toolbox~\cite{kolodyazhniy2026a})~\cite{kolodyazhniy2026ts}. Includes the network, layer, and synapse routines (\texttt{newnfknts.m}, \texttt{nfknetts.m}, \texttt{nfnlayerts.m}, \texttt{nfsts.m}), the training implementations (\texttt{trainfknts.m}, \texttt{trainnfknts.m}), and benchmark scripts for two spirals (\texttt{spir\_test\_nfknts.m}, \texttt{demo\_spirals\_fknts.m}, with \texttt{two\_spirals.dat}) and XOR (\texttt{demo\_xor\_fknts.m}). This previously unpublished two-layer prototype replaces each constant-consequent neo-fuzzy synapse with a univariate first-order Takagi--Sugeno model, $f(x) = \sum_{k} \mu_{k}(x)\,(w_{0,k} + w_{1,k} x)$. With complementary triangular membership functions, each synapse is piecewise quadratic between centers; clamping the outermost membership functions to $1$ preserves the partition of unity across $\mathbb{R}$ and yields linear extrapolation outside the outermost centers (important for hidden-layer outputs on unseen data). Because the model remains linear in its parameters, FKN alternating least-squares and NFKN hybrid training apply unchanged. The same synapse was later published independently as the extended neo-fuzzy neuron (ENFN) of order~$1$~\cite{bodyanskiy2015enfn}. Within the range of the centers the two coincide. As formulated in that paper, however, inputs are assumed to lie in $[0, 1]$ and the memberships are zero outside the centers' range, whereas here the clamped outer memberships give linear extrapolation, which matters especially for the hidden-layer outputs feeding the second layer on new data.
\end{itemize}
\par}

\noindent\emph{Provenance note:} Because these archives were first made public in December 2026 from private backups, their internal timestamps are documented transparently as archival context rather than as standalone priority proof. The domain-alignment algorithms themselves are independently established in peer-reviewed publications from 2007~\cite[Eq.~17]{kolodyazhniy2007} and 2011~\cite[Sec.~4]{kolodyazhniy2011}.

\subsection{PyTorch Reimplementation} \label{sec:package}

The open-source Python package \texttt{nfkn} (MIT license)~\cite{kolodyazhniy2026nfkn} reimplements FKN, NFKN, and MS-FNN with any number of hidden layers in PyTorch, with a scikit-learn interface. The hidden nodes are purely additive: the optional sigmoid activation of the hidden layers of MS-FNN is not implemented, and all nonlinearity of the hidden layers lies in the synapses. This choice was made for two reasons: without a sigmoid in the hidden nodes, the networks are less prone to saturation, which facilitates the training of deeper networks, and the hidden layers keep the direct relation to KAN layers described in Section~2. Classifiers are trained with the cross-entropy loss and sigmoid or softmax outputs by default. The membership functions, the SVD initialization, and the alternating least-squares training are tested against the archived MATLAB code. RPROP training re-positions the knots in every epoch as described in Section~3; it uses the variant available in PyTorch, which differs from the archived code in the step after a sign change of a gradient. First-order Takagi--Sugeno synapses are available as an option.

Beyond the original publications, the package offers training with the AdamW optimizer~\cite{loshchilov2019} and batch normalization~\cite{ioffe2015}. The outputs of each hidden layer are normalized, and the MFs of the following layer cover two standard deviations on either side of the mean. This is another way of matching the UoD to the hidden outputs. Because normalization is an affine map, it can be absorbed exactly into the positions of the MFs after training, so that the final network contains no normalization layers. The examples of the package include two spirals, $N$-parity, UCI letter recognition, and iterated prediction of the Mackey--Glass ($\tau = 30$) and laser time series.

\section*{Acknowledgments}

The author is deeply grateful to his PhD supervisor and co-author of many publications, Prof.\ Yevgeniy Bodyanskiy (Head of the Control Systems Research Laboratory, Kharkiv National University of Radioelectronics, Kharkiv, Ukraine), who introduced him to artificial neural networks, fuzzy sets, and the beautiful world of matrices, and who taught him to derive compact and efficient algorithms. He also shared the rare paper by Yamakawa et al.\ introducing the neo-fuzzy neuron~\cite{yamakawa1992}, which served as the basic building block for the FKN and NFKN architectures.

The author used large language models (Google Gemini and Anthropic Claude) to assist with drafting, LaTeX formatting and revision, and cross-checking bibliographic and equation references against the author's original 2004--2011 publications and archived MATLAB code. Anthropic Claude also assisted with the implementation, testing, and documentation of the \texttt{nfkn} package. All mathematical derivations, technical claims, and references were verified by the author, who takes full responsibility for the content of this manuscript.

\end{document}